\documentclass[11pt,letterpaper]{article}

\usepackage[T1]{fontenc}
\usepackage[utf8]{inputenc}
\usepackage{lmodern}
\usepackage[margin=1in]{geometry}
\usepackage{amsmath,amssymb}
\usepackage{graphicx}
\usepackage{booktabs}
\usepackage{array}
\usepackage{capt-of}
\usepackage[authoryear,round]{natbib}
\usepackage{xurl}
\usepackage[hidelinks]{hyperref}
\usepackage{microtype}

\title{Revisiting Cross-Lingual Alignment in the Era of Multilingual LLM Embeddings}
\author{Saughmon Boujkian \and Mehrdad Oveisi}
\date{}
\hypersetup{
  pdftitle={Revisiting Cross-Lingual Alignment in the Era of Multilingual LLM Embeddings},
  pdfauthor={Saughmon Boujkian and Mehrdad Oveisi}
}

\begin{document}

\maketitle
\begin{center}
University of British Columbia, 6200 University Blvd, Vancouver, BC, Canada\\
\small\texttt{sboujkia@student.ubc.ca}\quad\texttt{moveisi@cs.ubc.ca}
\end{center}

\begin{abstract}
Cross-lingual alignment methods are commonly used to improve multilingual embedding spaces by explicitly aligning representations across languages. However, modern pretrained multilingual sentence embeddings may already encode substantial universal semantic structure before explicit alignment. In this work, we evaluate nine families of alignment methods across two multilingual embedding backbones using multilingual sentence pairs spanning 88 languages. Our evaluation combines retrieval performance with geometric similarity analysis through Centered Kernel Alignment (CKA) and semantic separation analysis based on cosine similarity distributions and probabilistic ranking behavior. We find that alignment methods can learn substantially different projection structures while achieving similar cross-lingual retrieval performance, suggesting that comparable retrieval outcomes do not necessarily require similar learned transformations. Moreover, raw multilingual embeddings already achieve strong cross-lingual retrieval without explicit alignment, while many alignment methods provide only marginal improvements. We further show that highly anisotropic embedding spaces can nevertheless preserve robust semantic ordering across languages. Together, these results reveal a disconnect between learned transformation structure and retrieval behavior and motivate evaluating multilingual representations beyond retrieval metrics alone.
\end{abstract}
\noindent\textbf{Keywords:} 
cross-lingual alignment, multilingual embeddings, sentence retrieval, representation similarity, anisotropy

\section{Introduction}

Modern multilingual embedding models have demonstrated substantial cross-lingual semantic capabilities, enabling semantically equivalent sentences to be retrieved across languages without additional task-specific alignment. Nevertheless, explicit cross-lingual alignment methods continue to be developed to improve multilingual representation spaces through geometric transformations, contrastive objectives, and distribution matching.

This raises an important question: to what extent is additional cross-lingual alignment necessary when pretrained multilingual embedding models already exhibit strong cross-lingual retrieval performance? Furthermore, does improved retrieval performance necessarily correspond to improved geometric alignment, or can substantially different transformations produce similar downstream behavior?

\section{Related Work}

Early approaches to cross-lingual representation learning relied on bilingual supervision signals at varying granularities, including word-, sentence-, and document-level alignment. These methods explored paradigms such as linear mapping, joint optimization, pseudo-bilingual training, matrix factorization, compositional models, autoencoders, and bilingual skip-gram objectives \cite{ruder2019survey,faruqui2014improving,conneau2018word}.

With the emergence of multilingual large language models (LLMs), a new paradigm for generating embeddings appeared. Multilingual transformer models are typically trained jointly across many languages, and recent work suggests that cross-lingual semantic structure can emerge naturally from the Transformer architecture and large-scale multilingual pretraining \cite{bochkov2025tmlr-emergent}.

Nevertheless, explicit alignment methods continued to be applied on top of multilingual transformer embeddings. For example, \cite{xie2022discovering} identified and removed language-specific low-rank subspaces from multilingual transformer representations to improve language-agnostic semantic alignment, while \cite{zhao2021inducing} proposed post-hoc alignment and normalization techniques to reduce language identity bias and improve cross-lingual transfer.
Subsequent work further demonstrated that multilingual transformer models already organize token embeddings cross-lingually in meaningful ways, even without explicit translation supervision \cite{wen-yi-mimno-2023-hyperpolyglot}. However, these findings did not eliminate the motivation for further alignment research. Recent methods continued exploring activation-space steering for multilingual alignment \cite{zhang2025steering}, middle-layer representation alignment for cross-lingual transfer \cite{wang2025middle}, and multilingual embedding-space refinement approaches such as AlignX \cite{liu2025alignx}.

In summary, recent work suggests a growing debate in multilingual representation learning. On one hand, multilingual transformer models appear to develop substantial cross-lingual semantic structure during large-scale multilingual pretraining, often exhibiting strong zero-shot and retrieval performance even without explicit alignment supervision \cite{bochkov2025tmlr-emergent,wen-yi-mimno-2023-hyperpolyglot}. On the other hand, a wide range of post-hoc alignment methods continue to report improvements through geometric transformation, subspace manipulation, or activation-space steering \cite{xie2022discovering,zhao2021inducing,zhang2025steering,wang2025middle,liu2025alignx}. This raises an important open question: do explicit alignment methods meaningfully improve the underlying cross-lingual semantic structure of multilingual embedding spaces, or do standard retrieval-based evaluations overestimate the degree of improvement provided by alignment? Motivated by this question, recent work has increasingly emphasized the need for broader evaluation strategies that examine not only downstream retrieval performance, but also the geometric and semantic properties of multilingual representation spaces themselves.

Based on this, we hypothesize that pretrained multilingual sentence embeddings already contain substantial universal semantic structure before explicit alignment, and that explicit alignment methods may provide little improvement in retrieval-based metrics. Additionally, alignment methods may provide little consistent improvement to the underlying cross-lingual semantic geometry of the embedding space.

To investigate these hypotheses, our contributions are threefold. First, we systematically evaluate nine families of cross-lingual alignment methods across two multilingual embedding backbones and 88 languages. Second, we show that substantially different learned transformations can yield similar retrieval behavior, demonstrating that retrieval performance alone is insufficient to characterize the geometric structure induced by alignment. Third, we show that highly anisotropic multilingual embedding spaces can nevertheless preserve strong relative semantic ordering across languages.

\section{Methodology}

\subsection{Cross-Lingual Alignment Methods and Baselines}

To evaluate whether explicit cross-lingual alignment remains necessary in the presence of pretrained multilingual sentence embeddings, we test nine families of alignment methods. This broad comparison allows us to examine whether explicit alignment consistently provides substantial benefits across diverse alignment paradigms when applied to modern multilingual embeddings. Rather than reproducing individual recent methods such as \cite{zhang2025steering, wang2025middle, liu2025alignx}, we focus on nine broad alignment families that capture many of the underlying objectives and transformation paradigms used in these recent methods. 

These families include linear projection methods (OLS), correlation-based latent space learning (GCCA), and self-learning alignment techniques (VecMap). We additionally include adversarial distribution matching through a simplified MUSE setup, contrastive objectives such as InfoNCE, pairwise contrastive learning and supervised contrastive learning, as well as geometric subspace alignment methods. To capture broader distributional and structural properties, we further evaluate entropy-regularized optimal transport (Sinkhorn OT), manifold-preserving alignment with SUE, and deep shared latent representation learning using DVCCA. Table~\ref{tab:alignment_methods} in Appendix~\ref{app:detailed-alignment} describes the implemented methods.

In addition to these alignment algorithms, we include a baseline consisting of the raw pretrained multilingual sentence embeddings without any preprocessing, additional transformation, or alignment. The embeddings are stacked into a matrix where each row corresponds to a sentence in a particular language, and each column corresponds to a dimension of the embedding vector.

Additionally, we include a principal-component ablation baseline to investigate the contribution of dominant variance directions to cross-lingual retrieval performance. Specifically, we apply principal component analysis (PCA) to the embedding matrix, remove the first two principal components, and reconstruct the embeddings using the remaining components. This ablation allows us to examine whether dominant variance directions contribute to cross-lingual semantic retrieval or whether their removal preserves or improves retrieval performance. Importantly, removing dominant principal components does not necessarily destroy semantic information, as these directions may capture shared anisotropic structure rather than task-relevant semantic variation.

We obtain raw embeddings from two open-source multilingual models on Hugging Face: \texttt{BAAI/bge-m3} (denoted l) and \path{sentence-transformers/paraphrase-multilingual-mpnet-base-v2} (denoted r). Using two models allows us to assess whether the observed behavior is specific to a single embedding backbone.

\subsection{Evaluation Framework}

We evaluate multilingual alignment using three
complementary strategies: projection-level similarity,
cross-lingual retrieval, and semantic separation.

First, we quantify the structural similarity between
learned projection matrices using linear Centered
Kernel Alignment (CKA). For two projection matrices
$A$ and $B$, linear CKA is defined as

\begin{equation}
\operatorname{CKA}(A,B) =
\frac{\|A_c^\top B_c\|_F^2}
{\|A_c^\top A_c\|_F
 \|B_c^\top B_c\|_F},
\end{equation}

where $A_c$ and $B_c$ are column-centered matrices
and $\|\cdot\|_F$ denotes the Frobenius norm.
CKA is invariant to orthogonal transformations
and isotropic scaling.

Importantly, we compute CKA directly on learned
projection matrices, not on the transformed
sentence embeddings. Therefore, this analysis
characterizes the similarity of learned
transformation structures rather than the
geometric similarity of their resulting
representation spaces. Only methods producing
comparable projection matrices are included
in this analysis.

Second, we evaluate cross-lingual sentence retrieval
using the Tatoeba benchmark. For each query, we
construct a candidate pool containing one
semantically equivalent sentence in another
language and nine randomly sampled sentences
from unrelated semantic groups. We rank candidates
by cosine similarity and report Accuracy@1,
Recall@3, Recall@5, and mean reciprocal rank
(MRR). The complete sampling procedure is
described in Section~\ref{sec:retrieval_protocol}.

Third, we quantify semantic separation using cosine similarity between sentence embeddings:

\begin{equation}
s(u,v)=\frac{u^\top v}{\|u\|_2\|v\|_2}.
\end{equation}
Let $x^+$ denote a semantically equivalent sentence and $x^-$ a sentence from a different semantic group, relative to anchor $x$. We measure the average similarity gap and ranking probability as: 

\begin{align}
\Delta_s &=
\mathbb{E}[s(x,x^+)]-
\mathbb{E}[s(x,x^-)],\\
P_{\mathrm{rank}} &=
P(s(x,x^+)>s(x,x^-)).
\end{align}

The empirical ranking probability is the fraction of sampled comparisons in which positive-pair similarity exceeds negative-pair similarity. Values near $1$ indicate strong semantic ordering, whereas $0.5$ corresponds to chance-level discrimination under balanced sampling.

\section{Experiments}

\subsection{Datasets}

For cross-lingual alignment training, we use parallel sentence pairs with identical semantic meaning. Using the NLLB corpus, we collect 812,036 sentence pairs spanning 88 languages. 

For evaluation, we use the Tatoeba multilingual sentence retrieval benchmark, which contains semantically equivalent sentences across a wide range of languages and is commonly used for evaluating cross-lingual representation quality. We ensure that evaluation is performed only on languages observed during training in order to avoid confounding the results with unseen-language generalization effects.

\subsection{Training Regimes and Experimental Runs}

We define three training regimes based on effective data exposure: in the \texttt{f}, \texttt{ff}, and \texttt{fff} regimes, each training example is seen approximately once, twice, and three times, respectively. 

These regimes allow us to evaluate whether repeated exposure to the same multilingual sentence pairs improves alignment quality beyond increased dataset size alone.

For each regime (\texttt{f}, \texttt{ff}, and \texttt{fff}), we conduct 10 experiments with increasing data sizes. Each experiment is repeated three times with different random seeds, and the results are averaged. 

All experiments are conducted on a single NVIDIA GeForce RTX 3070 Ti GPU with 8 GB of VRAM using CUDA 13.2. For a detailed explanation of each run, see Appendix~\ref{runs-exp}.

After training, we begin evaluation. For each run, we retrieve 2,000 random sentences from the Tatoeba dataset and apply the three evaluation methods. The results reported in the following Results section are computed by averaging each metric across three repeated runs with different random seeds.

All experiments were implemented in PyTorch and executed with fixed random seeds. Code for the experimental framework is available at \url{https://github.com/soghomon-b/universal_embeddings.git}.

\subsection{Retrieval Protocol and Candidate Sampling}
\label{sec:retrieval_protocol}

For each evaluation trial, we sample an anchor sentence uniformly at random from the 2,000 Tatoeba evaluation clusters, together with a semantically equivalent positive drawn at random from the same cluster. Because each cluster contains exactly one sentence per language, the positive is always in a language different from the anchor's. We construct a candidate pool of size 10, containing one positive and nine negatives. The negatives are sampled uniformly at random, without replacement, from all sentences belonging to the other clusters, with no constraint on their language, so pools may include sentences in the anchor's own language. Candidate pools are fixed across alignment methods within a run, since every method is evaluated on the identical sequence of trials generated from the same seed. They are resampled across experimental seeds. Where applicable, anchor and candidate representations are projected into the learned space and $L_2$-normalized before cosine-similarity ranking. We evaluate 500 queries per run, with anchors sampled with replacement across trials, and report Accuracy@1, Recall@3, Recall@5, and mean reciprocal rank; chance-level Accuracy@1 is 0.10. Negatives never come from the anchor's own cluster, but we did not deduplicate sentence text across clusters, nor did we explicitly check for overlap between the training bitext and the Tatoeba evaluation set.

\section{Results}

We investigated three training-data exposure regimes, corresponding to approximately one, two, and three exposures per training example. Across the evaluated methods and metrics, we observed no statistically significant differences between regimes after Benjamini--Hochberg correction ($p_{\mathrm{FDR}} > 0.05$).
Consequently, the following analyses focus on the
single-exposure ($f$) regime. The complete comparison, including statistical tests and numerical results, is provided in Appendix~\ref{app:training_regimes}.

\subsection{CKA Analysis of Projection Matrices}

To further investigate whether alignment methods converge toward similar embedding transformations despite comparable retrieval performance, we evaluate the structural similarity between their learned projection matrices using Centered Kernel Alignment (CKA), a representation-similarity metric that measures the degree to which two learned transformations preserve similar geometric structure while remaining invariant to orthogonal transformations and isotropic scaling.

Since diagonal entries trivially correspond to self-similarity, we focus exclusively on off-diagonal CKA values between different alignment methods.

Across 9,171 off-diagonal comparisons, the average CKA similarity is low (mean $= 0.055$; SD $= 0.119$), with a median of $0.0$. Furthermore, 71.9\% of all off-diagonal comparisons fall below $0.05$, 79.4\% fall below $0.10$, and 92.8\% fall below $0.20$. Only 1.9\% of comparisons exceed $0.50$ CKA similarity.

We conduct one-sample tests against several similarity thresholds. Wilcoxon signed-rank tests show that the median off-diagonal CKA is significantly below thresholds of $0.05$, $0.10$, $0.20$, and $0.50$ ($p \ll 0.001$ in all cases). Similarly, one-sample t-tests show that the mean off-diagonal CKA is significantly below thresholds of $0.10$, $0.20$, and $0.50$.

Because pairwise CKA comparisons may share projection matrices, the observations are not necessarily statistically independent. Accordingly, these hypothesis tests are interpreted as exploratory, with the descriptive distribution of CKA values
providing the primary evidence for differences between learned transformation structures.

However, the results suggest that alignment methods can learn structurally dissimilar projection matrices despite comparable retrieval performance. However, these differences do not necessarily extend to the resulting sentence representations.

\subsection{Retrieval Analysis}

\begin{figure}[t]
    \centering
    \includegraphics[width=\linewidth]{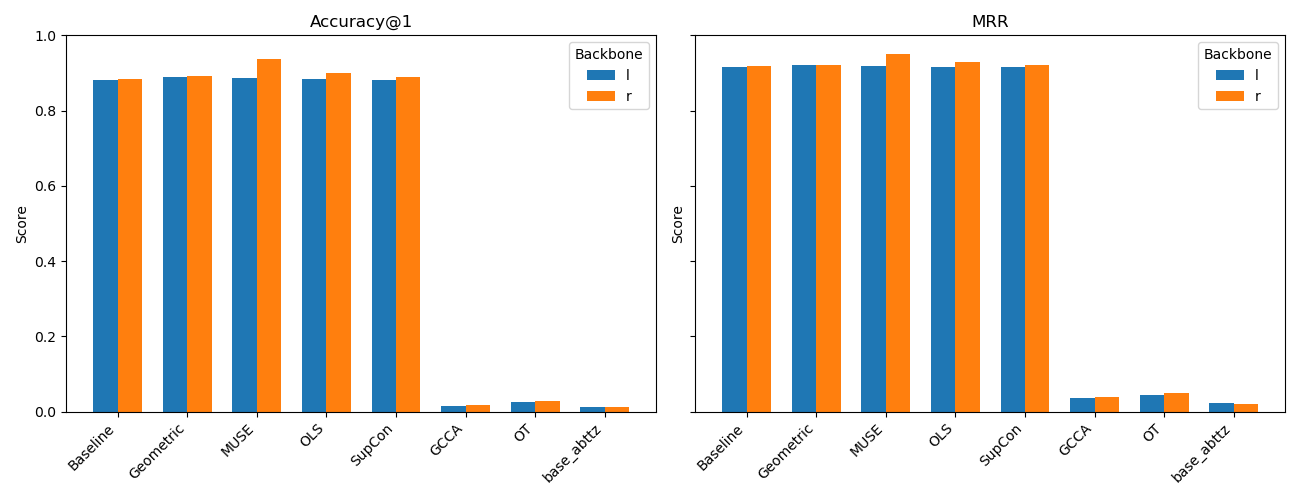}
    \caption{Retrieval performance across alignment methods for BGE-M3 (\texttt{l}) and multilingual MPNet (\texttt{r}).}
    \label{fig:retrieval-performance}
\end{figure}

After analyzing the geometric similarity between embedding transformations, we next evaluate whether these differences translate into downstream retrieval performance. Figure \ref{fig:retrieval-performance} shows the retrieval performance of all alignment methods across the two multilingual embedding backbones. Across both Accuracy@1 and MRR, the raw baseline embeddings already achieve consistently strong retrieval performance. The baseline obtains Accuracy@1 scores of 0.880 and 0.884 for \texttt{l} and \texttt{r}, respectively, while achieving MRR scores above 0.91 in both settings.

Most alignment methods provide only modest gains over the pretrained baseline. Geometric alignment improves Accuracy@1 from 0.880 to 0.890 on \texttt{l} ($p_{\mathrm{FDR}}=1.14\times10^{-3}$) and from 0.884 to 0.891 on \texttt{r} ($p_{\mathrm{FDR}}=0.104$), corresponding to improvements of at most one percentage point. SupCon remains close to the baseline, achieving Accuracy@1 scores of 0.877 and 0.874 on \texttt{l} and \texttt{r}, respectively. Its difference is not significant on \texttt{l} ($p_{\mathrm{FDR}}=0.303$), whereas the decrease on \texttt{r} is statistically significant but practically small. Significance was evaluated using Welch's t-tests and Mann--Whitney U tests with FDR correction.

In contrast, several methods substantially degrade retrieval performance. GCCA reduces Accuracy@1 from 0.880 to 0.110 on \texttt{l} embeddings and from 0.884 to 0.110 on \texttt{r} embeddings ($p_{\mathrm{FDR}} < 10^{-80}$ in both cases). Similarly, OT yields a very low retrieval performance of approximately 0.10 Accuracy@1 across both embedding backbones ($p_{\mathrm{FDR}} < 10^{-80}$). While MUSE achieves the strongest retrieval performance overall, improving Accuracy@1 from 0.884 to 0.936 on \texttt{r} embeddings ($p_{\mathrm{FDR}} = 2.73 \times 10^{-20}$), many alignment methods nevertheless remain close to the unaligned baseline despite producing substantially different projection geometries in the earlier CKA analysis.

Overall, these findings suggest that strong pretrained multilingual embeddings already encode substantial cross-lingual semantic structure before additional
alignment. Although some alignment methods improve retrieval performance, others provide marginal gains or substantially degrade accuracy. Together with the CKA analysis, these results demonstrate that comparable retrieval performance can coexist with structurally dissimilar learned projection matrices. However, this does not establish differences in the geometry of the resulting sentence representations.

\subsection{Anisotropy and Semantic Separation}

\begin{figure}[htbp]
    \centering

    \begin{minipage}[t]{0.47\textwidth}
        \centering
        \includegraphics[width=\linewidth,height=0.21\textheight,keepaspectratio]{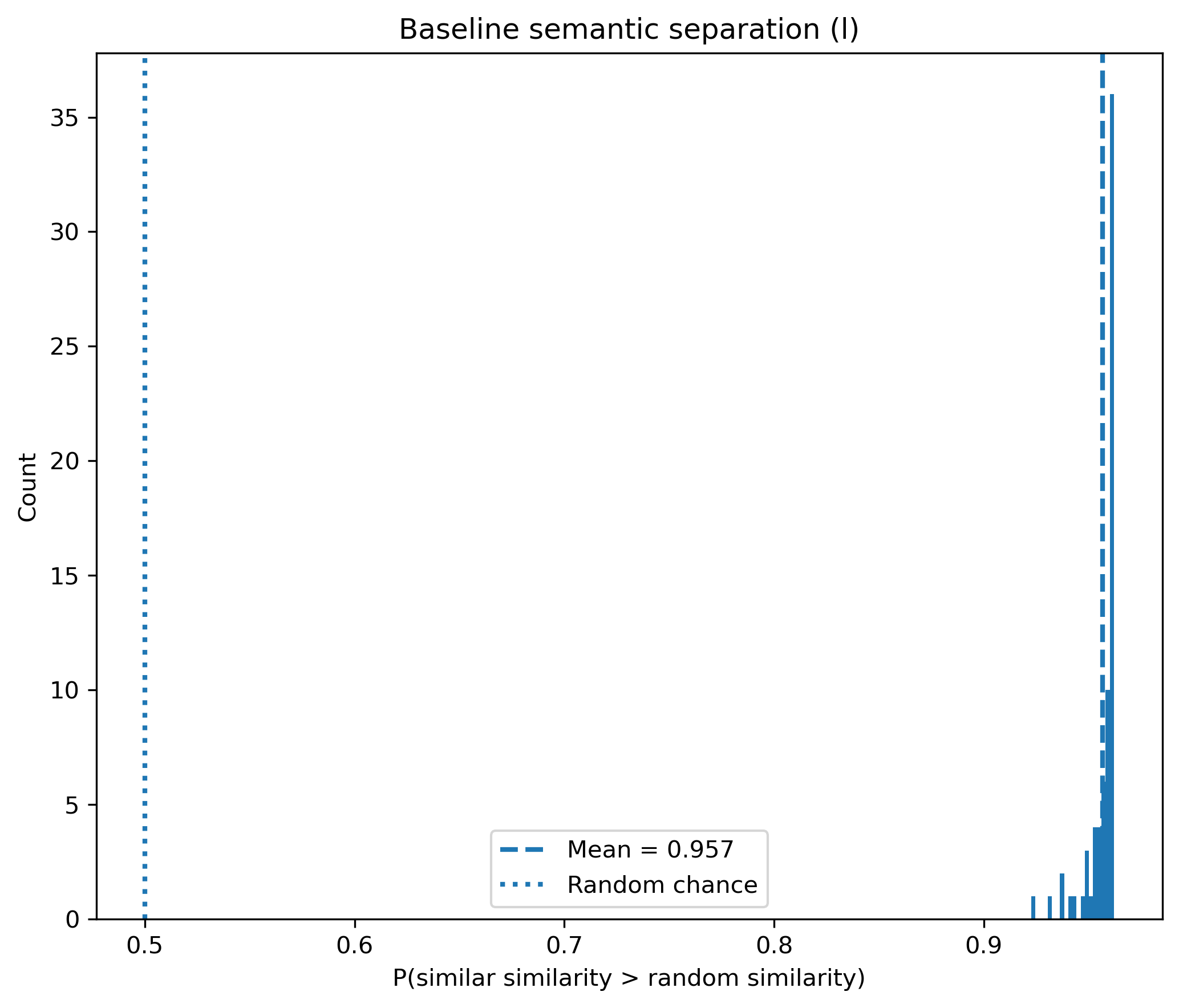}

        \footnotesize (a) \texttt{l}: ranking probability
    \end{minipage}
    \hfill
    \begin{minipage}[t]{0.47\textwidth}
        \centering
        \includegraphics[width=\linewidth,height=0.21\textheight,keepaspectratio]{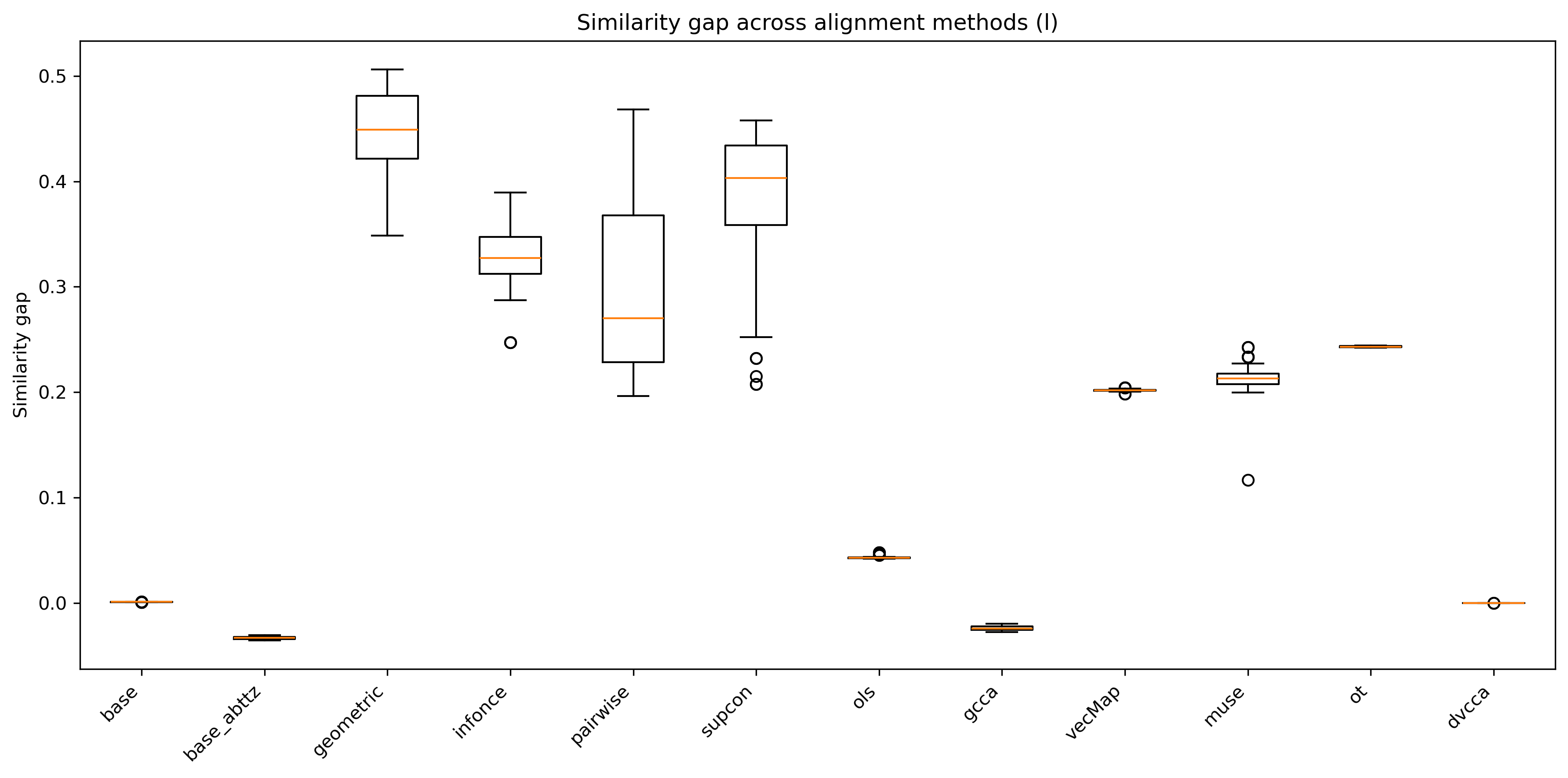}

        \footnotesize (b) \texttt{l}: similarity gap
    \end{minipage}

    \medskip
    \begin{minipage}[t]{0.47\textwidth}
        \centering
        \includegraphics[width=\linewidth,height=0.21\textheight,keepaspectratio]{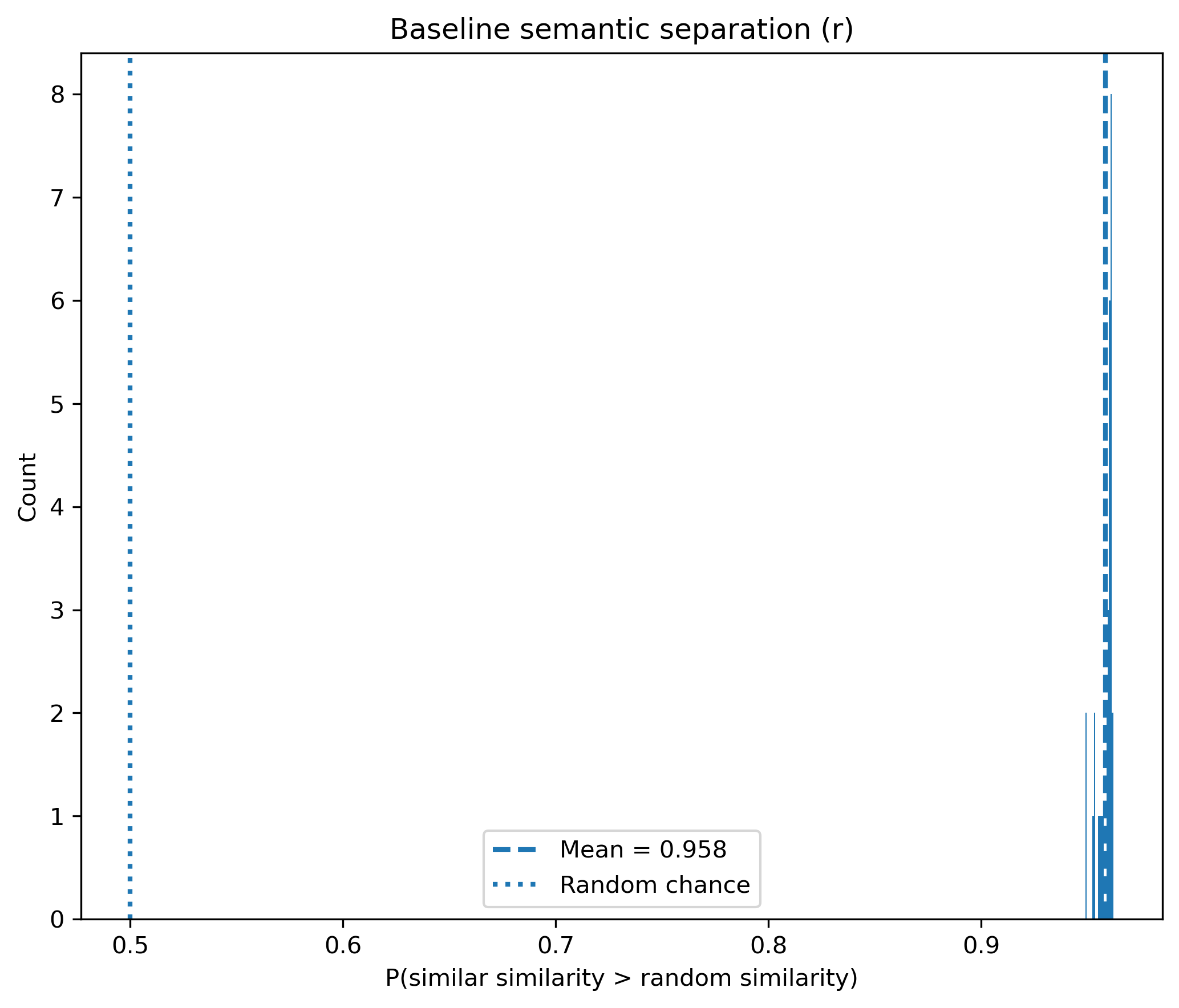}

        \footnotesize (c) \texttt{r}: ranking probability
    \end{minipage}
    \hfill
    \begin{minipage}[t]{0.47\textwidth}
        \centering
        \includegraphics[width=\linewidth,height=0.21\textheight,keepaspectratio]{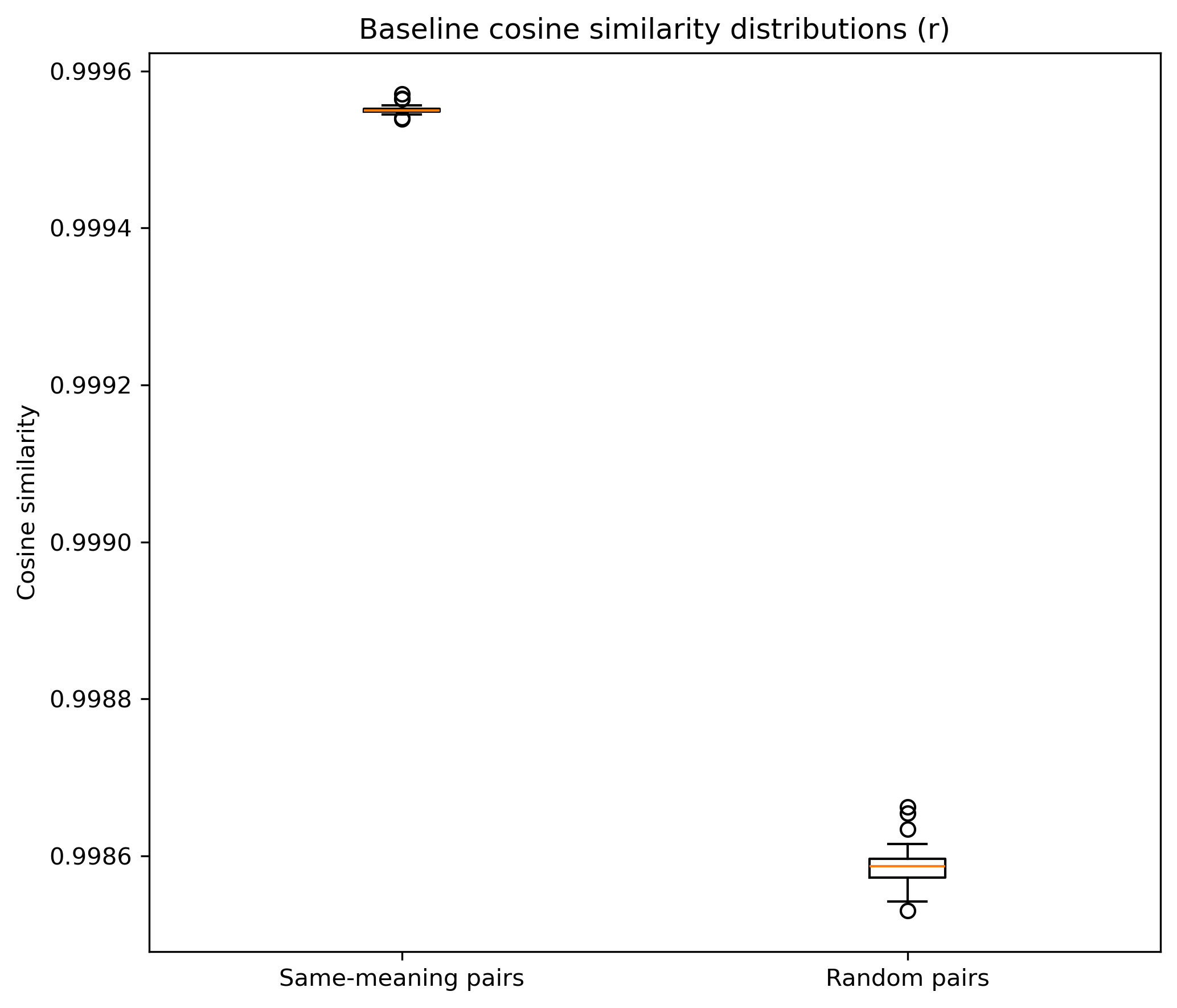}

        \footnotesize (d) \texttt{r}: similarity distribution
    \end{minipage}

    \caption{Baseline semantic-separation distributions for BGE-M3 (\texttt{l}) and multilingual MPNet (\texttt{r}). Panels (a,c) show ranking probabilities, (b) the similarity gap, and (d) the similarity distribution.}
    \label{fig:baseline-distributions}
\end{figure}

Although the retrieval experiments demonstrate that the raw multilingual embeddings already achieve strong downstream performance, retrieval metrics alone do not fully characterize the underlying structure of the embedding space. In particular, high retrieval accuracy may still emerge in highly compressed or anisotropic representation spaces where semantic meaning is poorly separated in absolute terms. We therefore further analyze the semantic geometry of the baseline embedding spaces using cosine similarity distributions and the probability that same-meaning sentence pairs are more similar than random cross-group pairs.

Figure \ref{fig:baseline-distributions} visualizes the semantic separation behavior of the raw multilingual embedding baselines for the \texttt{l} and \texttt{r} embedding backbones. Subfigures (a) and (c) show ranking-probability histograms, while (b) shows a similarity-gap distribution and (d) shows a similarity distribution. Together, these results reveal a key property of the baseline multilingual embedding spaces: although the embeddings are highly anisotropic, they nevertheless preserve strong relative semantic structure across languages.

For both \texttt{l} and \texttt{r}, the average cosine similarity between same-meaning sentence pairs is extremely high, reaching 0.999552 and 0.999551, respectively. However, random cross-group sentence pairs also exhibit extremely high cosine similarity values of 0.998595 and 0.998588. Correspondingly, the average cosine distances remain extremely small for both same-meaning pairs (0.000448 and 0.000449) and random pairs (0.001405 and 0.001412). These results indicate that the baseline embedding spaces are strongly anisotropic, with nearly all embeddings concentrated within a narrow angular region of the representation space.

Despite this severe anisotropy, the baseline embeddings still preserve remarkably strong semantic ordering. The probability that a same-meaning sentence pair has higher cosine similarity than a random cross-group pair reaches 95.7\% for \texttt{l} and 95.8\% for \texttt{r}, substantially exceeding random chance (50\%). The probability histograms in Figure~\ref{fig:baseline-distributions}(a,c) show values concentrated near 0.96 across runs. Furthermore, paired t-tests and Wilcoxon signed-rank tests confirm that same-meaning similarities remain significantly larger than random similarities for both embedding backbones (\texttt{l}: paired t-test $p = 7.94 \times 10^{-107}$, Wilcoxon $p = 1.21 \times 10^{-13}$; \texttt{r}: paired t-test $p = 7.01 \times 10^{-49}$, Wilcoxon $p = 8.65 \times 10^{-7}$).

Importantly, the similarity-gap results indicate that many explicit alignment methods substantially increase the gap relative to the baseline. Geometric alignment achieves median similarity gaps near 0.45, while SupCon and InfoNCE consistently maintain gaps above 0.30. In contrast, the raw baseline embeddings exhibit similarity gaps near 0.001 due to their highly compressed cosine geometry. Nevertheless, despite this extremely small absolute separation, the baseline embeddings still preserve robust relative semantic ranking, as evidenced by the consistently high probability that same-meaning similarities exceed random similarities.

Thus, strong anisotropy does not necessarily imply weak semantic structure: despite cosine similarities concentrated near 1.0, the baseline embeddings preserve relative semantic ordering and strong cross-lingual retrieval performance.

\section{Conclusion}

We investigated the necessity of additional
cross-lingual alignment for pretrained multilingual
sentence embeddings across nine alignment families,
two embedding backbones, and 88 languages.

Our results reveal three principal findings.
First, raw multilingual embeddings already achieve
strong cross-lingual retrieval, while additional
alignment produces heterogeneous outcomes, ranging
from improvements to substantial degradation.
Second, alignment methods can learn structurally
dissimilar projection matrices while achieving
comparable retrieval performance, although
projection-level CKA does not establish the geometry
of the resulting representations.
Third, despite highly concentrated cosine
similarities, raw embeddings preserve strong
relative semantic ordering.

These findings motivate evaluating multilingual
alignment beyond retrieval accuracy alone,
particularly through direct analyses of transformed
representations and broader downstream tasks.

\section{Limitations}

Our study has several limitations. First, our geometric comparison primarily relies on Centered Kernel Alignment (CKA) between learned projection matrices rather than directly comparing the resulting sentence representations. Consequently, low CKA values demonstrate differences between learned transformation structures but do not necessarily establish that the transformed embedding spaces exhibit equally dissimilar semantic geometries.

Second, our evaluation is restricted to sentence-level cross-lingual retrieval using Tatoeba. These relationships may differ for longer documents, domain-specific text, or downstream tasks involving multilingual reasoning and generation.

Finally, the experiments cover two embedding backbones and languages represented in the alignment training data. Further evaluation across additional architectures, language-resource settings, and unseen languages is necessary to establish the generality of our findings.

\bibliographystyle{plainnat}
\bibliography{references}

\begin{thebibliography}{10}
\providecommand{\natexlab}[1]{#1}
\providecommand{\url}[1]{\texttt{#1}}
\expandafter\ifx\csname urlstyle\endcsname\relax
  \providecommand{\doi}[1]{doi: #1}\else
  \providecommand{\doi}{doi: \begingroup \urlstyle{rm}\Url}\fi

\bibitem[Bochkov(2025)]{bochkov2025tmlr-emergent}
Andrey Bochkov.
\newblock Emergent semantics beyond token embeddings: Transformer lms with
  frozen visual unicode representations.
\newblock \emph{Transactions on Machine Learning Research}, 2025.
\newblock URL
  \url{https://mlanthology.org/tmlr/2025/bochkov2025tmlr-emergent/}.

\bibitem[Conneau et~al.(2018)Conneau, Lample, Ranzato, Denoyer, and
  J{\'e}gou]{conneau2018word}
Alexis Conneau, Guillaume Lample, Marc'Aurelio Ranzato, Ludovic Denoyer, and
  Herv{\'e} J{\'e}gou.
\newblock Word translation without parallel data.
\newblock In \emph{International Conference on Learning Representations}, 2018.

\bibitem[Faruqui and Dyer(2014)]{faruqui2014improving}
Manaal Faruqui and Chris Dyer.
\newblock Improving vector space word representations using multilingual
  correlation.
\newblock In \emph{Proceedings of the 14th Conference of the European Chapter
  of the Association for Computational Linguistics}, pages 462--471, 2014.

\bibitem[Liu et~al.(2025)]{liu2025alignx}
Minghao Liu et~al.
\newblock Alignx: Refining multilingual representation alignment in large
  language models.
\newblock \emph{arXiv preprint arXiv:2509.24338}, 2025.

\bibitem[Ruder et~al.(2019)Ruder, Vuli{\'c}, and S{\o}gaard]{ruder2019survey}
Sebastian Ruder, Ivan Vuli{\'c}, and Anders S{\o}gaard.
\newblock A survey of cross-lingual word embedding models.
\newblock \emph{Journal of Artificial Intelligence Research}, 65:\penalty0
  569--631, 2019.

\bibitem[Wang et~al.(2025)]{wang2025middle}
Yuxuan Wang et~al.
\newblock Middle-layer representation alignment for cross-lingual transfer in
  fine-tuned llms.
\newblock \emph{arXiv preprint arXiv:2502.14830}, 2025.

\bibitem[Wen-Yi and Mimno(2023)]{wen-yi-mimno-2023-hyperpolyglot}
Andrea~W Wen-Yi and David Mimno.
\newblock Hyperpolyglot {LLM}s: Cross-lingual interpretability in token
  embeddings.
\newblock In Houda Bouamor, Juan Pino, and Kalika Bali, editors,
  \emph{Proceedings of the 2023 Conference on Empirical Methods in Natural
  Language Processing}, pages 1124--1131, Singapore, December 2023. Association
  for Computational Linguistics.
\newblock \doi{10.18653/v1/2023.emnlp-main.71}.
\newblock URL \url{https://aclanthology.org/2023.emnlp-main.71/}.

\bibitem[Xie et~al.(2022)Xie, Zhao, Yu, and Li]{xie2022discovering}
Zhihui Xie, Handong Zhao, Tong Yu, and Shuai Li.
\newblock Discovering low-rank subspaces for language-agnostic multilingual
  representations.
\newblock In \emph{Proceedings of the 2022 Conference on Empirical Methods in
  Natural Language Processing}, pages 5617--5633. Association for Computational
  Linguistics, 2022.

\bibitem[Zhang et~al.(2025)]{zhang2025steering}
Yifan Zhang et~al.
\newblock Steering into new embedding spaces: Enhancing cross-lingual alignment
  in multilingual language models.
\newblock In \emph{Proceedings of the 63rd Annual Meeting of the Association
  for Computational Linguistics}, 2025.

\bibitem[Zhao et~al.(2021)Zhao, Eger, Bjerva, and Augenstein]{zhao2021inducing}
Wei Zhao, Steffen Eger, Johannes Bjerva, and Isabelle Augenstein.
\newblock Inducing language-agnostic multilingual representations.
\newblock In \emph{Proceedings of the 10th Joint Conference on Lexical and
  Computational Semantics (*SEM 2021)}, pages 229--240. Association for
  Computational Linguistics, 2021.

\end{thebibliography}
\clearpage

\appendix

\section{Explanation of runs} \label{runs-exp}
\begin{table}[htbp]
\centering
\small
\setlength{\tabcolsep}{3pt}

\resizebox{\columnwidth}{!}{%
\begin{tabular}{cccccccc}
\hline
\textbf{Run} & \textbf{Seed} & \textbf{Data Size} & \textbf{Epochs} & $n_{\min}$ & $n_{\max}$ & $K$ & $r$ \\
\hline
lf11  & 56 & 500    & 10 & 50   & 51   & 50 & 128 \\
lf12  & 23 & 1000   & 10 & 100  & 101  & 50 & 128 \\
lf13  & 43 & 2000   & 10 & 200  & 201  & 50 & 128 \\
lf14  & 76 & 5000   & 10 & 500  & 501  & 50 & 128 \\
lf15  & 85 & 10000  & 10 & 1000 & 1001 & 50 & 128 \\
lf16  & 16 & 20000  & 10 & 2000 & 2001 & 50 & 128 \\
lf17  & 98 & 40000  & 10 & 4000 & 4001 & 50 & 128 \\
lf18  & 16 & 60000  & 30 & 2000 & 2001 & 50 & 128 \\
lf19  & 8  & 80000  & 30 & 2666 & 2667 & 50 & 128 \\
lf110 & 75 & 100000 & 30 & 3333 & 3334 & 50 & 128 \\
\hline
\end{tabular}%
}
\caption{Experimental configurations with increasing data sizes.}
\label{tab:runs}
\end{table}

In Table \ref{tab:runs}, $n_{\min}$ and $n_{\max}$ denote the minimum and maximum number of samples used,  $K$ and $r$ denote geometric hyperparameters used by the geometric alignment method. Although additional hyperparameters were available, we vary only these parameters, as preliminary experiments indicated that they had the greatest impact on performance.

Table \ref{tab:runs} summarizes the experimental configurations used for the \texttt{BAAI/bge-m3} embedding model (denoted \texttt{l}) across different data regimes. The regimes progressively increase the amount of training data, allowing us to evaluate how alignment behavior changes as more multilingual sentence pairs are introduced. The same setup is repeated with \path{sentence-transformers/paraphrase-multilingual-mpnet-base-v2} (denoted \texttt{r}).

\section{Effect of Repeated Exposure Regimes}
\label{app:training_regimes}

We evaluate whether repeated exposure to the same multilingual sentence pairs improves alignment quality by comparing the \textbf{f}, \textbf{ff}, and \textbf{fff} training regimes. Across all evaluated metrics, including Accuracy@1, MRR, cosine similarity, similarity gap, and $P(\mathrm{sim}_{same} > \mathrm{sim}_{random})$, we observe only minor fluctuations between regimes and no consistent monotonic improvement as exposure increases.

To formally test these differences, we conduct one-way ANOVA and Kruskal--Wallis tests across the three regimes for every evaluated method and metric. After correcting for multiple comparisons using the Benjamini--Hochberg procedure, no statistically significant differences are observed across regimes ($p_{\mathrm{FDR}} > 0.05$ in all cases).

For example, the base multilingual embedding model achieves Accuracy@1 scores of 0.884, 0.880, and 0.867 under the \textbf{f}, \textbf{ff}, and \textbf{fff} regimes, respectively (ANOVA $p = 0.061$), while the geometric method achieves 0.891, 0.891, and 0.884 respectively (ANOVA $p = 0.380$). Similar stability is observed across retrieval and semantic separation metrics.
These results suggest that repeated exposure provides limited additional benefit once strong pretrained multilingual sentence embeddings are used as the underlying representation space. Consequently, in the following analyses, we restrict our attention to the single-pass (\texttt{f}) runs of both LLMs in order to isolate differences arising from the alignment methods themselves rather than repeated training exposure.

\section{Detailed Explanation of Alignment Methods}
\label{app:detailed-alignment}

\begin{center}
\small
\setlength{\tabcolsep}{3pt}
\begin{tabular}{>{\raggedright\arraybackslash}p{0.19\linewidth} >{\raggedright\arraybackslash}p{0.21\linewidth} p{0.51\linewidth}}
\toprule
\textbf{Family} & \textbf{Implemented} & \textbf{Description} \\
\midrule

Linear alignment & OLS &
Learns a linear transformation that directly maps embeddings from one language space into another by minimizing reconstruction error. \\

Correlation methods & GCCA &
Projects multilingual embeddings into a shared latent space by maximizing correlations across languages. \\

Self-learning & VecMap &
Iteratively refines bilingual mappings through self-generated dictionaries and alignment updates without requiring extensive supervision. \\

Adversarial & Simplified MUSE &
Uses adversarial training to align embedding spaces by making transformed embeddings indistinguishable across languages. \\

Contrastive & InfoNCE, Pairwise, SupCon &
Pulls semantically equivalent embeddings closer while pushing unrelated embeddings apart using contrastive objectives. \\

Subspace & Geometric &
Aligns embeddings through geometric or spectral structure preservation within lower-dimensional subspaces. \\

Distribution matching & Sinkhorn OT &
Matches embedding distributions across languages using entropy-regularized optimal transport. \\

Manifold & SUE &
Preserves local neighborhood and manifold structure while aligning multilingual embedding spaces. \\

Autoencoder & DVCCA &
Learns a shared latent representation across languages using deep multi-view variational autoencoding. \\

\bottomrule
\end{tabular}

\captionof{table}{Overview of multilingual embedding alignment families and the methods implemented in this work.}
\label{tab:alignment_methods}
\end{center}

\end{document}